\documentclass{mirod}

\graphicspath{{figures/}}
\usepackage{multirow}

\providecommand{\titlebreak}{ }
\newcommand{\papertitle}{MiroHOI: From Multi-View Human-Object Interaction\titlebreak
to Cross-Embodiment Robot Learning}

\newif\ifpreprint

\newcommand{\tabnowrap}[1]{\ifpreprint #1\else\mbox{#1}\fi}

\definecolor{kaiyangnote}{HTML}{0072B2}
\definecolor{borannote}{HTML}{D55E00}
\definecolor{jitingnote}{HTML}{009E73}
\definecolor{yuyangnote}{HTML}{CC79A7}
\definecolor{zhouyingchengnote}{HTML}{8000FF}
\definecolor{wjcomment}{HTML}{FF0000}

\definecolor{ljtgreen}{HTML}{006B46}

\newcommand{\LJTPending}[1]{\mbox{\textsf{[#1]}}}
\newcommand{\LJTvalue}[1]{\csname ljtdata@#1\endcsname}
\expandafter\def\csname ljtdata@countscope\endcsname{\LJTPending{COUNT-SCOPE}}
\expandafter\def\csname ljtdata@vlamodel\endcsname{\LJTPending{VLA-MODEL}}
\expandafter\def\csname ljtdata@updatesteps\endcsname{\LJTPending{STEPS}}
\expandafter\def\csname ljtdata@batchsize\endcsname{\LJTPending{BATCH}}
\expandafter\def\csname ljtdata@actionhorizon\endcsname{\LJTPending{HORIZON}}
\expandafter\def\csname ljtdata@trainingseeds\endcsname{\LJTPending{N-SEEDS}}
\expandafter\def\csname ljtdata@evaltrials\endcsname{\LJTPending{N-TRIALS}}
\expandafter\def\csname ljtdata@settleseconds\endcsname{\LJTPending{SETTLE}}
\expandafter\def\csname ljtdata@timeoutseconds\endcsname{\LJTPending{TIMEOUT}}
\expandafter\def\csname ljtdata@matchedRetargetMacro\endcsname{\LJTPending{SR}}
\expandafter\def\csname ljtdata@coverageRetargetMacro\endcsname{\LJTPending{SR}}
\expandafter\def\csname ljtdata@matchedTeleopMacro\endcsname{\LJTPending{SR}}
\expandafter\def\csname ljtdata@coverageTeleopMacro\endcsname{\LJTPending{SR}}
\expandafter\def\csname ljtdata@matchedMixedMacro\endcsname{\LJTPending{SR}}
\expandafter\def\csname ljtdata@coverageMixedMacro\endcsname{\LJTPending{SR}}
\expandafter\def\csname ljtdata@matchedGain\endcsname{\LJTPending{DELTA}}
\expandafter\def\csname ljtdata@coverageGain\endcsname{\LJTPending{DELTA}}

\newif\ifljtOnlyDocument
\makeatletter
\AtBeginDocument{%
  \@ifpackageloaded{hyperref}{\hypersetup{citecolor=black}}{}%
  \let\ljt@originalcite\@cite
  \def\@cite#1#2{{\color{black}\ljt@originalcite{#1}{#2}}}%
  \let\ljt@originalbibitem\bibitem
  \def\bibitem{\color{black}\ljt@originalbibitem}%
}
\makeatother
\preprinttrue
\newcommand{\teaserblock}{%
  \centering
  \includegraphics[width=\linewidth]{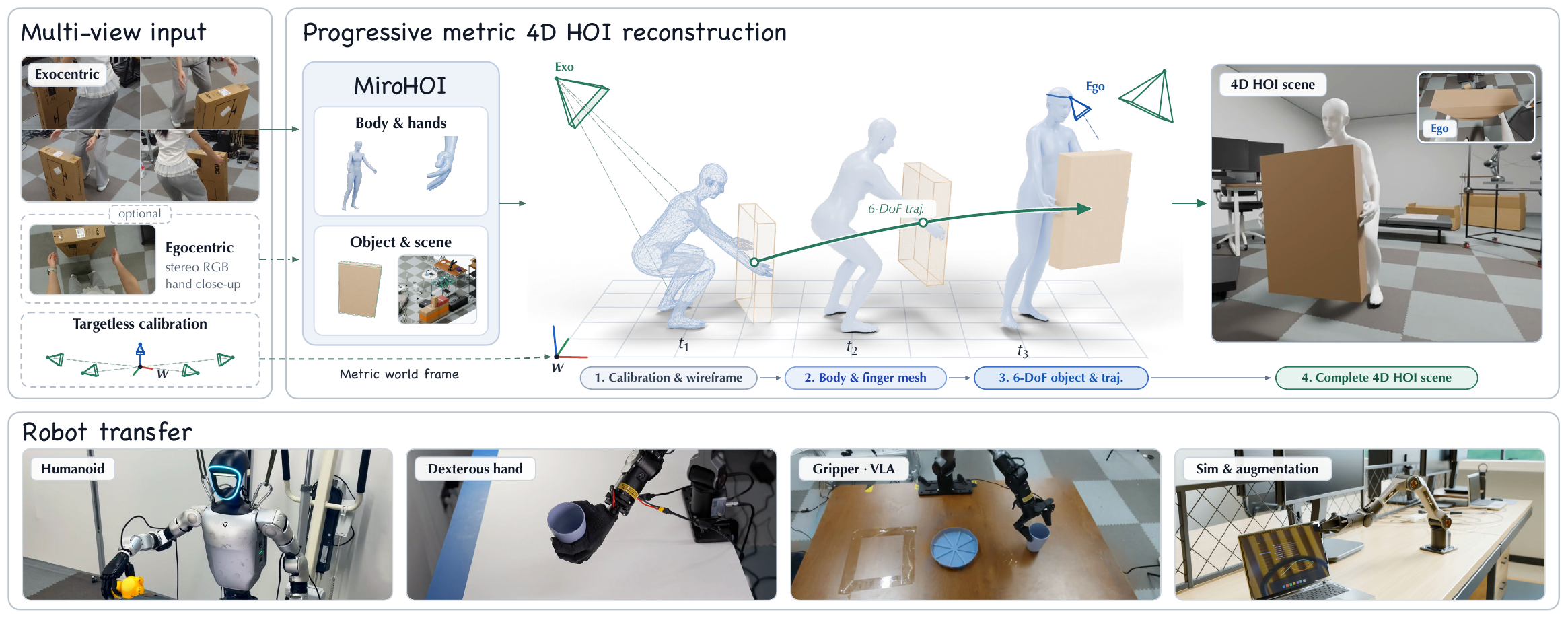}
  \vspace{-5pt}
  \captionof{figure}{MiroHOI is a portable, marker-free system that bridges
   multi-view whole-body human--object interaction and cross-embodiment robot learning.
   It recovers global body motion, finger articulation, scene geometry,
   and object 6-DoF trajectories in a shared metric world frame, and transfers these interactions
   into executable trajectories and augmented training data for humanoid loco-manipulation,
   dexterous hands, and gripper-equipped arms.}
  \vspace{-15pt}   
  \label{fig:teaser}%
}

\title{\papertitle}

\author[*,\dagger]{Zhouyingcheng Liao}
\author[*]{Kaiyang Ji}
\author[*]{Boran Wang}
\author[*]{Jiting Liu}
\author{Zhen Yuan}
\author{Jun Ma}
\author{Yuyang Yang}
\author{Ruize Yang}
\author{Zijing Yang}
\author{Jianwei Feng}
\author{Yifan Wu}
\author{Huaijin Pi}
\author{Taku Komura}
\author[\dagger]{Wenjia Wang}

\affiliation{Miro Dynamics}
\affiliation{The University of Hong Kong}

\contribution[*]{equal contribution}
\contribution[\dagger]{project lead}

\metadata[Blog]{\url{https://mirod.ai/blog/mirohoi}}
\abstract{% 1. 立意：从人类视频学习是具身智能 scale up 和灵巧操作的关键路径
Learning from human behavior is a scalable route toward dexterous,
general-purpose embodied intelligence.
However, turning human demonstrations into cross-embodiment robot policies requires capturing the full human--object--scene interaction in a unified metric frame and transferring it across morphologies, which remains challenging with a portable, marker-free setup.
We present MiroHOI, a portable, low-cost human-to-robot system
that closes this gap built from exocentric stereo cameras and one egocentric stereo camera.
Our visual calibration ties the cameras into a single metric world frame without a checkerboard or marker rig, within which we reconstruct whole-body motion, object meshes and trajectories, and scene geometry.
A retargeting algorithm then maps the reconstructed human interactions onto robots across embodiments.
MiroHOI achieves significant improvement on targetless calibration, multi-view human motion reconstruction, and object tracking.
We also show that MiroHOI-generated demonstrations transfer more effectively across humanoids, dexterous hands, and gripper-equipped arms than baselines, raising real-robot success for VLA learning.
}

\hypersetup{
  pdftitle={MiroHOI: From Multi-View Human-Object Interaction to Cross-Embodiment Robot Learning},
  pdfauthor={Zhouyingcheng Liao, Kaiyang Ji, Boran Wang, Jiting Liu, Zhen Yuan, Jun Ma, Yuyang Yang, Ruize Yang,\\ Zijing Yang, Jianwei Feng, Yifan Wu, Huaijin Pi, Taku Komura, Wenjia Wang},
  pdflang={en-US},
}

\begin{document}
\maketitle

% Non-floating teaser below the title box.
\begin{minipage}{\linewidth}
  \teaserblock
\end{minipage}
\vspace{10pt}

% 一句一行，不在句中折行。注释行不产生分段，只有空行才是 \par。
% 走向：现有采集范式不够 -> 人类数据可扩展且天然耦合 -> 直接记录人的路线也不完整 -> 我们的系统 -> 我们的方法 -> 重定向与评测 -> 贡献
% 完整展开版在 introduction_long.tex，这里是压缩版
\section{Introduction}
\label{sec:introduction}
\begin{table*}[!ht]
  \centering
  \caption{Hardware and capabilities of human-centered 4D human--object interaction capture systems. Targetless calib. denotes automatic visual calibration from scene features, without a checkerboard, AprilTag, or marker rig; costs are approximate public retail prices.}
    \vspace{-10pt}
  
  \label{tab:acquisition_comparison}
  % Column widths are fractions of \textwidth so the table fits both the
  % two-column ICRA span (7in) and the single-column preprint measure.
  % The preprint sets the table one size larger, so the text columns give back
  % a little width to the five unbreakable check columns.
  % \acqw picks the ICRA width first, the preprint width second. The ICRA
  % branch keeps the original inch values untouched; only the preprint branch,
  % which sets the table one size larger on a wider measure, gives width back
  % to the five unbreakable check columns on the right.
  \ifpreprint
    \fontsize{6.5}{7.8}\selectfont
    \def\acqw#1#2{#2}%
  \else
    \fontsize{6}{6.8}\selectfont
    \def\acqw#1#2{#1}%
  \fi
  \setlength{\tabcolsep}{1.5pt}
  \renewcommand{\arraystretch}{0.90}
  \begin{tabular*}{\textwidth}{@{\extracolsep{\fill}}>{\raggedright\arraybackslash}p{\acqw{0.62in}{0.0797\textwidth}}>{\centering\arraybackslash}p{\acqw{0.24in}{0.0370\textwidth}}>{\raggedright\arraybackslash}p{\acqw{0.8in}{0.0926\textwidth}}>{\raggedright\arraybackslash}p{\acqw{0.97in}{0.1247\textwidth}}>{\raggedright\arraybackslash}p{\acqw{1.35in}{0.1530\textwidth}}>{\raggedright\arraybackslash}p{\acqw{0.70in}{0.0977\textwidth}}>{\centering\arraybackslash}p{\acqw{0.48in}{0.0686\textwidth}}ccccc@{}}
    \toprule
    Dataset / system & Year & Wearable / marker & Fixed cameras & Dynamic / ego cameras & Object model & Cost (USD) & Ego & Body & Hands & Targetless calib. & Portable \\
    \midrule
    HOI4D~\cite{liu2024hoi4d4degocentricdataset}
      & 2022 & Head rig & -- & \tabnowrap{Kinect v2 + RealSense D455} & Multi-view scan & $\sim$0.6K & \checkmark & -- & \checkmark & -- & \checkmark \\
    BEHAVE~\cite{Bhatnagar_2022_CVPR}
      & 2022 & -- & 4$\times$ Azure Kinect & -- & Handheld 3D scan & $\sim$21.6K & -- & \checkmark & -- & -- & Partial \\
    ARCTIC~\cite{Fan_2023}
      & 2023 & Hand/object markers & 54$\times$ Vicon + 8$\times$ RGB & 1$\times$ ego RGB & Artec + 3dMD & $\geq$300K & \checkmark & \checkmark & \checkmark & -- & -- \\
    OakInk2~\cite{Zhan_2024}
      & 2024 & Hand/object markers & 12$\times$ OptiTrack + 3$\times$ RGB & 1$\times$ ego RGB & Pre-scanned mesh & $\sim$50K & \checkmark & \checkmark & \checkmark & -- & -- \\
    SHOW3D~\cite{rim2026show3dcapturingscenes3d}
      & 2026 & 8-kg backpack rig & 5$\times$ OptiTrack & \tabnowrap{8$\times$ mono + Quest 3 stereo} & Pre-scanned mesh & $\sim$45K & \checkmark & -- & \checkmark & -- & \checkmark \\
    \textbf{MiroHOI}
      & \textbf{2026} & \textbf{--} & \textbf{4$\times$ stereo} & \textbf{1$\times$ stereo} & \textbf{\tabnowrap{Camera-orbit video}} & \textbf{$\sim$1.2K} & \checkmark & \checkmark & \checkmark & \checkmark & \checkmark \\
    \bottomrule
  \end{tabular*}
  \vspace{-10pt}
\end{table*}

% 第 1 段：先打遥操作和手持设备，再转到人类数据
% 1. 立意：数据供给是瓶颈
% 2. 两者的问题：要人实时操作专用硬件、绑定一种本体、动作还更慢更不流畅
% 3. 内容：都只覆盖 manipulation，难以扩到 loco-manipulation
% 4. 转折：人类数据可扩展，且行为天然耦合
The supply of demonstration data remains a central bottleneck for embodied intelligence.
Teleoperation~\cite{aloha2team2024aloha2enhancedlowcost} and handheld devices such as UMI~\cite{chi2024umi} do not scale: every trajectory needs an operator working in real time on hardware tied to one embodiment, and the interface makes the motion slower and less fluent.
Both are also confined to manipulation and hard to extend to loco-manipulation.
Human data are the largest scalable source that overcomes these limits, and human behavior is coupled by nature rather than split into locomotion and manipulation.

% 第 2 段：直接记录人的路线，可扩展性和几何完整性二选一，末尾收到重定向的空缺
% 1. 保几何：光学动捕 / 棚内多视角，代价是固定场地和手动标定
% 2. 保可扩展：野外和第一人称视频缺共同度量坐标、物体几何与 6-DoF、场景几何
% 3. 收口：重定向是空缺
Existing human capture methods trade scalability against geometric completeness.
Optical motion capture and studio multi-view systems keep the geometry, but their fixed infrastructure and manual calibration confine capture to the studio.
In-the-wild and egocentric videos keep the scalability, yet often lack a shared metric frame, object tracking, or scene geometry.
The interaction also has to be carried onto robots whose morphology differs from the human body, and retargeting across embodiments remains challenging.

% 第 3 段：我们的系统和重建
% 1. 系统 + 标定：可配置双目阵列 + ego，不贴标记；自动无标定板
% 2. 人体：多视角条件的 diffusion 先验，DDIM 后期用重投影修正，ego 补近距离手部观测
% 3. 物体：单独一段绕拍视频建网格，跨视角选同一个位姿解 6-DoF，遮挡帧做轮廓细化
% 4. 收口：重建的输出包括哪些
To address this gap, we introduce MiroHOI, a portable, low-cost human-to-robot data system built from a configurable multi-view stereo setup and an egocentric view that turns marker-free whole-body interactions into cross-embodiment robot training data~(Fig.~\ref{fig:teaser}).
Automatic calibration ties the cameras into a single metric world frame from scene features alone, without a calibration target.
Within this frame, a diffusion prior conditioned on all views models body and finger motion over time and is corrected by multi-view reprojection at the late DDIM~\cite{song2020denoising} steps, with the egocentric view covering the hands when contact occludes the fixed cameras.
For each object, we reconstruct a mesh from a separate orbit video, then track its 6-DoF trajectory with one shared pose across views per frame, refined by a silhouette objective under occlusion.
The result is one synchronized record of the interaction in a common metric world frame: full-body and finger motion, the object mesh and its 6-DoF trajectory, and the scene geometry.
% 第 4 段：重定向
% 1. 总做法：保接触关系和任务结果，不逐关节复制；几何参考引导策略
% 2. 人形：残差策略驱动冻结的全身控制器
% 3. 灵巧手和机械臂合讲
% 4. 收口：场景增强重渲 + 自动文本标注，构成下游训练数据
A retargeting algorithm then carries these interactions onto robots by preserving contact relations and task outcomes rather than copying joint angles: geometric references guide a reinforcement learning policy under each robot's kinematic and physical constraints.
On a humanoid, robot-proportioned SMPL-X~\cite{Pavlakos_2019_CVPR} motion gives body and wrist targets, and an object-aware residual policy drives a frozen whole-body controller~\cite{xie2026grailgeneratinghumanoidlocomanipulation}.
For a dexterous hand it tracks the object while matching the reference fingertip contacts; for a gripper-equipped arm, planned references let it learn the grasp--transport--release objective with varied execution paths.
We then augment the scene, re-render each rollout into visually diverse episodes, and annotate them automatically, forming complete training data for downstream robot foundation models.

% 第 5 段：评测。不列具体数据集和 baseline 名字，留给 Experiments
% 1. 先组件，再全链路的三类本体
% 2. 收口：结论一句
We evaluate the components first: calibration against independent fiducial references, human motion reconstruction against recent multi-view and monocular methods, and object tracking against optical motion capture.
On a humanoid, we retarget the captured interactions and measure how much of each the robot completes and how closely it follows the reference.
For the dexterous hand we compare object-tracking accuracy with recent methods, and for the robot arm we train vision--language--action (VLA) policies on a real robot against teleoperated data at the same budget.
MiroHOI significantly improves targetless calibration, multi-view human motion reconstruction, and object tracking, and its data improves policy learning on all three embodiments.

% 三条贡献分别对应第 3、4、5 段
Our contributions are threefold:
\begin{itemize}
  \item A portable, low-cost, marker-free HOI-to-robot system built from multiple exocentric cameras and one egocentric camera, together with 98.25 hours of recorded human--object interaction data.
  \item A targetless multi-view HOI reconstruction pipeline that recovers full-body and finger motion, object meshes and 6-DoF trajectories, and scene geometry in one metric world frame as a unified interface for physical robot transfer.
  \item A cross-embodiment retargeting and visual augmentation pipeline that carries these interactions onto humanoids, dexterous hands, and gripper-equipped arms, with the generated robot data improving policy learning on all three.
\end{itemize}

\section{Related Work}
\label{sec:related_work}

\subsection{Whole-Body Humanoid Loco-Manipulation}
Human-to-humanoid transfer requires geometric retargeting and physical
control. VideoMimic reconstructs humans and scenes from exocentric videos
to learn contextual whole-body skills such as stepping, climbing, and
sitting~\cite{allshire2025visualimitationenablescontextual}.
GMR examines how retargeting quality affects motion
tracking~\cite{araujo2025retargetingmattersgeneralmotion}, while SONIC
learns a generalist whole-body tracking controller from large-scale
motion data~\cite{luo2025sonic}. GRAIL combines 3D assets and video
priors with robot-proportioned reconstruction, retargeting, and
object-aware control for
loco-manipulation~\cite{xie2026grailgeneratinghumanoidlocomanipulation}.
MiroHOI instead bridges physical multi-view human--object interaction
directly with cross-embodiment retargeting, physics-based tracking,
and policy learning, closing the loop from real-world capture to robot execution.

\subsection{Human--Object Interaction Data Acquisition}
Human--object interaction (HOI) datasets trade off body coverage, hand
detail, and deployment cost.
HOI4D provides low-cost egocentric RGB-D capture but lacks full-body
motion~\cite{liu2024hoi4d4degocentricdataset}. BEHAVE captures full-body
interactions with four fixed Azure Kinect
cameras~\cite{Bhatnagar_2022_CVPR}. ARCTIC and OakInk2 provide detailed
hands and egocentric views but rely on markers and optical motion
capture~\cite{Fan_2023,Zhan_2024}. SHOW3D uses a mobile multi-camera
backpack but still requires OptiTrack and lacks full-body
motion~\cite{rim2026show3dcapturingscenes3d}.

As summarized in Table~\ref{tab:acquisition_comparison}, MiroHOI combines
egocentric views, full-body motion, and articulated hands in a portable
four-stereo-camera setup. Targetless visual calibration reduces setup
effort, while a camera-orbit video replaces dedicated object scanning.
Interaction capture requires neither attached markers nor a backpack,
reducing reliance on studio infrastructure.

\subsection{Human Video for Robot Learning}
Human video supports robot learning at scale, but recoverable actions
depend on viewpoint and body coverage. Exocentric methods such as
VideoMimic support global human--scene reconstruction and whole-body
control~\cite{allshire2025visualimitationenablescontextual}.
Egocentric methods such as EgoMimic, EgoDex, and EgoScale primarily
use hand and arm motion for manipulation
learning~\cite{kareer2024egomimicscalingimitationlearning,hoque2026egodexlearningdexterousmanipulation,zheng2026egoscalescalingdexterousmanipulation}.
Do As I Do accepts both viewpoints but focuses on dexterous
hand--object interaction rather than full-body
locomotion~\cite{paliwal2026idodexterousmanipulation}.

Video2Policy and Video2Sim2Real use simulation-based reconstruction
to turn video into manipulation policies or motion
priors~\cite{ye2025video2policyscalingmanipulationtasks,han2026video2sim2realfullstackautonomousdexterous}.
RoboWheel and EgoInfinity recover hand--object trajectories for
cross-embodiment
retargeting~\cite{zhang2025robowheeldataenginerealworld,wang2026egoinfinitywebscale4dhandobject}.
MiroHOI jointly reconstructs global locomotion, full-body and finger
motion, and object state from the same physical interaction, preserving
metric alignment, temporal synchronization, and human--object
relationships, and directly converts these unified interactions into
cross-embodiment robot training data for downstream policy learning.

\section{Method}
\label{sec:method}

\begin{figure*}[!t]
  \centering
  \includegraphics[width=0.9\textwidth]{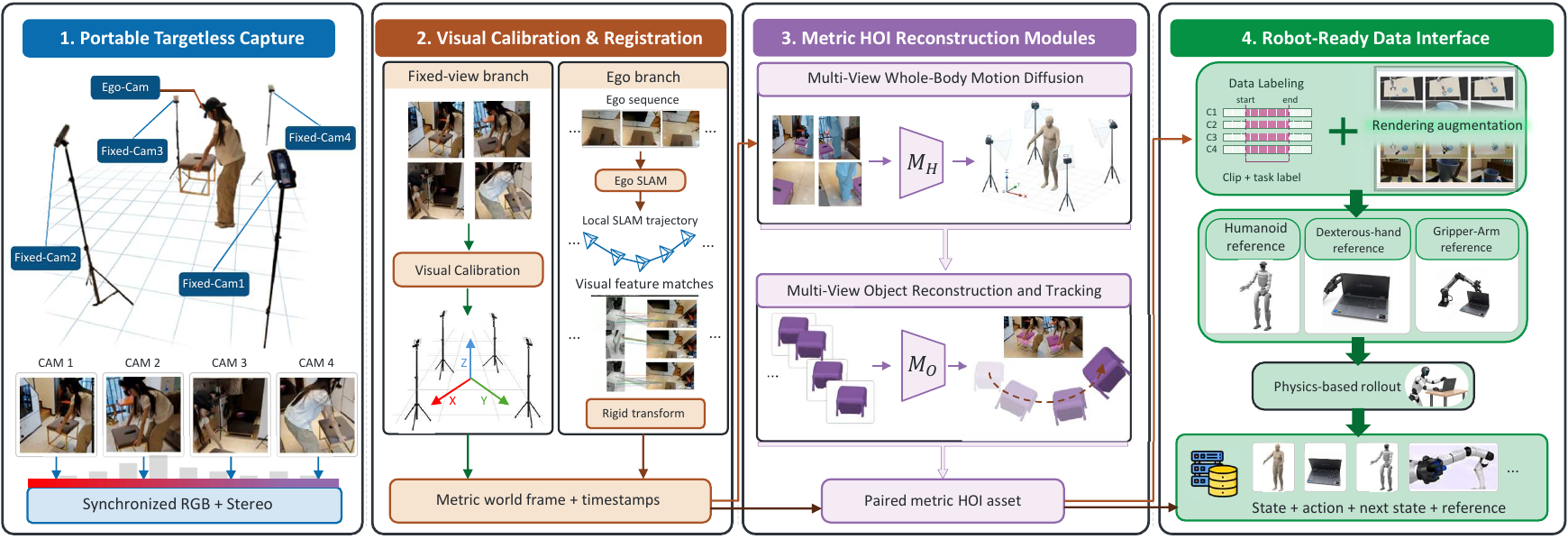}
  \vspace{-10pt}
  \caption{MiroHOI overview. Synchronized multi-view observations
  are registered to a shared metric world frame for human--object
  reconstruction. The resulting assets support robot references,
  physics-based rollout, and visual data augmentation.
  Figs.~\ref{fig:human_method} and~\ref{fig:object_method} detail the
  human and object reconstruction modules separately, and Fig.~\ref{fig:robot_data} details the cross-embodiment retargeting and robot data generation pipeline.}
  \label{fig:method_overview}
  \vspace{-15pt}
\end{figure*}

\subsection{System Overview}
\label{sec:capture}
MiroHOI converts multi-view recordings of whole-body human--object
interactions into synchronized, metrically aligned assets for robot
retargeting and control. As illustrated in
Fig.~\ref{fig:method_overview}, the pipeline consists of capture and
calibration, human and object reconstruction, and robot-data generation.
Our multi-camera capture system supports 3--10 stereo cameras. In this work, we use 4 exocentric cameras and 1 ego-view camera to balance
reconstruction quality and operational simplicity. Each device records stereo video at $1920\times1080$ pixels per view. 
We synchronize all recordings
using shared scene audio via audio correlation and
GCC-PHAT refinement\cite{knapp1976generalized}.
The aligned recordings are trimmed to their shared valid interval
and sampled on a common 30\,Hz timeline.

FoundationStereo\cite{Wen_2025_CVPR} estimates depth from calibrated
stereo pairs, with known baselines providing metric scale.
One head-mounted egocentric stereo camera provides close-range
observations of hand--object interactions.
Targetless visual calibration establishes a shared metric world frame for the fixed cameras. The ego-view camera frame is then registered to this world frame
(Sec.~\ref{sec:calibration_method}).
The human
branch recovers whole-body motion using a temporal motion prior
and multi-view observations (Sec.~\ref{sec:human_method}). The object branch reconstructs a
reusable metric mesh from a separate orbit sequence and estimates
its 6-DoF trajectory from multi-view recordings~(Sec.~\ref{sec:object_method}).
% FoundationStereo\cite{Wen_2025_CVPR} estimates depth from each calibrated
% stereo pair, with the known stereo baseline providing metric scale.
% A head-mounted XREAL BEAM Pro captures close-range
% egocentric RGB observations of hand--object interactions.
% Targetless visual calibration estimates inter-camera extrinsics and
% establishes a shared metric world frame. Reconstruction then proceeds
% through human and object branches under the same calibration and
% timeline. The human branch combines a multi-view-conditioned temporal
% motion prior with reprojection guidance to recover local body motion,
% while separate estimates of root motion, body shape, and hand motion complete the human reconstruction. The object branch
% reconstructs a reusable metric mesh from a separate orbit sequence
% and recovers its 6-DoF trajectory by fusing per-view pose estimates
% across cameras and temporal anchors, followed by offline stabilization.

The resulting interaction representation comprises a human mesh $M_H$ parameterized by SMPL-X parameters
$\{\Theta_t = (\boldsymbol{\theta}_t^{\mathrm{root}},
\boldsymbol{\theta}_t^{\mathrm{body}},
\boldsymbol{\theta}_t^{\mathrm{hand}},
\mathbf{p}_t, \boldsymbol{\beta})\}$,
scene geometry $M_S$, a reusable object mesh $M_O$, and object poses
$\{\mathbf{T}_{O,t}^{W}\}$.
The SMPL-X parameters denote root orientation, body pose, hand pose,
global translation, and subject-specific body shape, respectively.
The object pose $\mathbf{T}_{O,t}^{W}\in SE(3)$ maps object-local
coordinates into the shared world frame.
These spatially aligned assets and synchronized motion sequences
provide a unified HOI representation for cross-embodiment retargeting
and robot learning, supporting whole-body humanoid loco-manipulation
as well as dexterous-hand and gripper-arm manipulation~(Secs.~\ref{sec:retargeting} and~\ref{sec:dataset}).

\subsection{Targetless Visual Calibration \& Registration}
\label{sec:calibration_method}
Using the synchronized recordings, we place the fixed and ego cameras in a shared metric world without extra calibration targets in the scene. Device intrinsics and paired stereo geometry are given information. The first fixed device's left camera defines the world frame.

\textbf{Fixed-view calibration.}
VGGT\cite{Wang_2025_CVPR} initializes the camera extrinsics,
and RoMaV2\cite{Edstedt_2025_RoMaV2} establishes static-scene
correspondences across fixed views.
We aggregate these matches over multiple timestamps and
back-project the matched image points into their respective
camera coordinate systems using depths sampled from the stereo depth maps.
We then refine the camera extrinsics by minimizing the rigid
alignment loss between corresponding points under the
relative camera transforms.
Camera intrinsics and the known left-to-right stereo transforms
remain fixed, with the metric stereo baselines constraining scale.

% \textbf{Fixed-view calibration.}
% VGGT\cite{Wang_2025_CVPR} initializes the camera extrinsic matrices, and RoMaV2\cite{Edstedt_2025_RoMaV2} matches static scene points across fixed views. We aggregate these matches over multiple timestamps, with stereo depth guiding additional matches in the right views. We then jointly refine the fixed-camera poses $P$ and scene points $X$:
% {\small
% \begin{equation}
% \vspace{-5pt}
% \begin{aligned}
% \min_{P,X}\quad &
% \sum_{(v,k)\in O}
% \ell(P_v\mathbf X_k,\mathbf u_{vk}) \\
% \text{s.t.}\quad &
% P_r^i=B^iP_l^i,\quad \forall i,\qquad P_l^1=I.
% \end{aligned}
% \label{eq:fixed_stereo_calibration}
% \end{equation}
% }

% Here $P_v$ maps world points into view $v$, $\mathbf u_{vk}$ is the observed image location of point $\mathbf X_k$, and $O$ contains the accepted observations. The loss $\ell$ compares predicted and observed unit viewing directions, scaled by focal length, with a soft-$L_1$ penalty to reduce the influence of inconsistent matches. For each device $i$, $B^i$ is the known left-to-right transform. Its metric translation constrains scale, while intrinsics and $B^i$ remain fixed. Left and right observations receive equal nominal weights, and each fixed-camera pose is shared across timestamps.
\textbf{Ego-view registration.}
The egocentric stereo camera's onboard visual--inertial SLAM
provides the ego-camera trajectory $T^S_{C_e,t}$ in its local
metric frame $S$, using the device-provided camera--IMU
calibration and timestamp synchronization.
A single rigid transform $T^W_S \in SE(3)$ places the trajectory
in the fixed-camera world $W$:
$T^W_{C_e,t}=T^W_S T^S_{C_e,t}$.
To estimate this transform, RoMaV2 matches static scene points
between ego and fixed views. We filter these matches by confidence
and use fixed-view stereo depth to recover the corresponding
3D world positions.
We estimate the alignment from the retained correspondences
across multiple timestamps.
This preserves the relative motion and metric scale of the
SLAM trajectory.
Together, the calibrated fixed views and registered ego views
provide a common reference for human and object reconstruction.

\textbf{Scene frame.}
To make the reconstruction simulation-ready, we align the shared
world to inertial gravity measured by the ego-view camera and fix a
floor origin and heading.
The same rigid transform is applied to all cameras, to the human and
object trajectories, and to the scene meshes, so their relative
geometry is preserved.
A separately fitted tabletop defines the support surface.

\subsection{Multi-View Whole-Body Motion Diffusion}
\label{sec:human_method}

\begin{figure}[tp]
  \centering
  \includegraphics[width=0.9\linewidth]{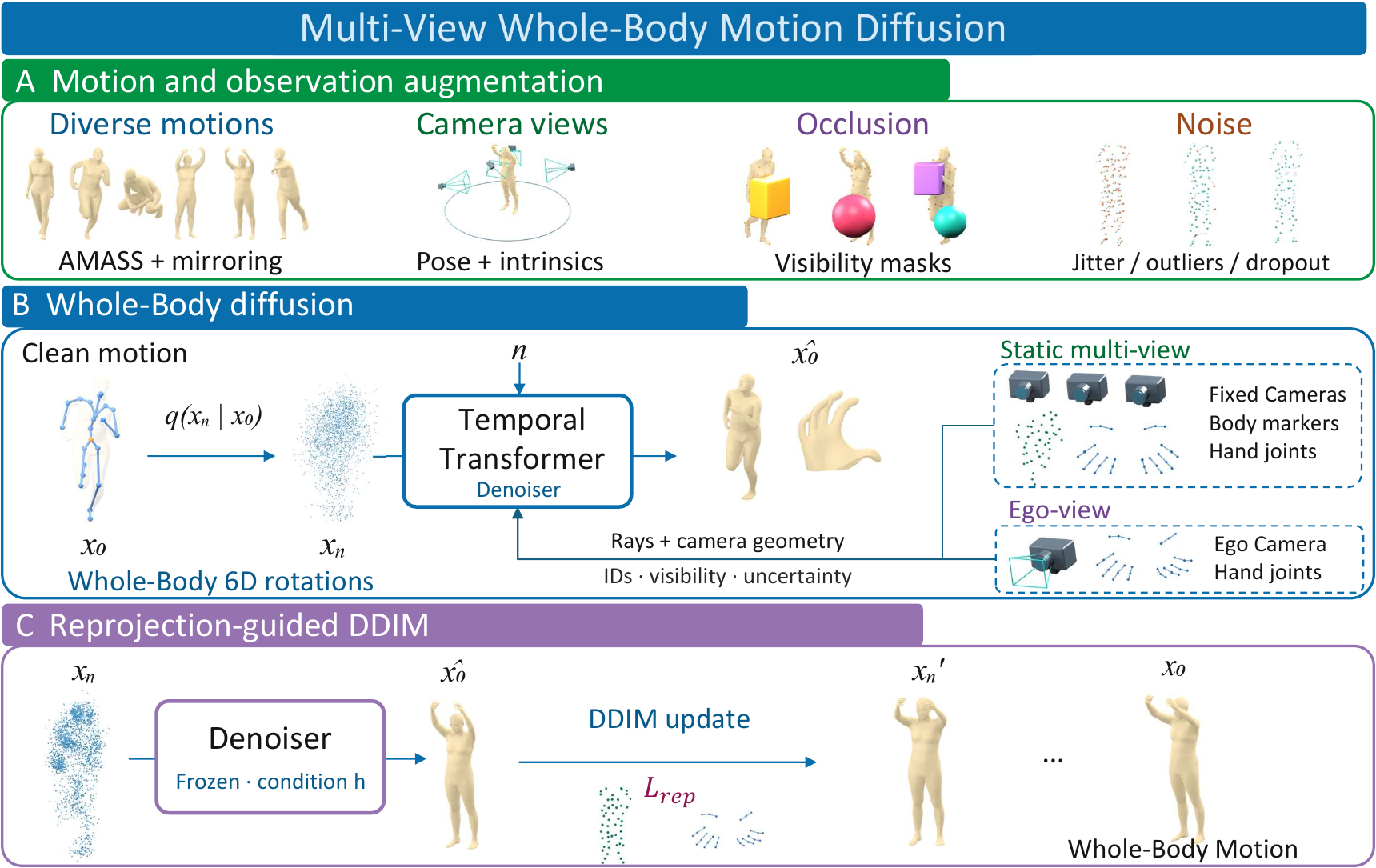}
  \vspace{-10pt}
  \caption{Human motion reconstruction.
Multi-view observations condition a motion diffusion prior,
with reprojection guidance at late sampling steps.}
  \label{fig:human_method}
  \vspace{-15pt}
\end{figure}

A conditional diffusion transformer reconstructs body and finger motion
from calibrated views, with multi-view reprojection guidance
(Fig.~\ref{fig:human_method}).

\textbf{Motion representation and conditioning.}
The diffusion state $\mathbf{x}_0\in\mathbb{R}^{T\times D}$ ($D=306$) contains
standardized 6D rotations\cite{Zhou_2019_CVPR} of 21 non-root body
and 30 finger joints.

At inference, MAMMA~\cite{cuevas2026mamma} extracts
512 landmarks with fixed SMPL-X surface correspondences
from each fixed view, while ViTPose\cite{vitpose} estimates 2D hand joints
from both fixed and ego views.
Multi-view SMPL-X fitting initializes root orientation
$\boldsymbol\theta_t^{\mathrm{root}}$, global translation $\mathbf p_t$,
and shape $\boldsymbol\beta$. With cameras fixed, it minimizes
confidence-weighted landmark reprojection error across views,
optimizing one root transform per frame and one sequence-shared shape
in the metric world frame. Fixed during guidance, these estimates
combine with generated local rotations to form full motion.

% For both training and inference, each undistorted observation
% $\mathbf{u}_{tvm}$ is encoded as a camera-frame unit ray
% $\mathbf{d}_{tvm}
% =K_v^{-1}\bar{\mathbf{u}}_{tvm}/
% \|K_v^{-1}\bar{\mathbf{u}}_{tvm}\|_2$,
% where $K_v$ is the intrinsic matrix and
% $\bar{\mathbf{u}}_{tvm}$ is the homogeneous image coordinate.
% The condition $\mathbf{h}_t$ comprises rays from both streams,
% observation identities, uncertainty, visibility, body shape,
% and world-to-camera extrinsics:
% $P_v^{\mathrm{fix}}$ for each fixed camera and
% $P_t^{\mathrm{ego}}$ for the moving ego camera.
% Invalid observations are masked, and the conditioning sequence
% $\mathbf{h}=(\mathbf{h}_1,\ldots,\mathbf{h}_T)$ remains fixed
% throughout diffusion sampling.
Each undistorted observation $\mathbf{u}_{tvm}$ is encoded
as a camera-frame unit ray
$\mathbf{d}_{tvm}=K_v^{-1}\bar{\mathbf{u}}_{tvm}/
\|K_v^{-1}\bar{\mathbf{u}}_{tvm}\|_2$,
with intrinsics $K_v$ and homogeneous pixels $\bar{\mathbf u}_{tvm}$.
Let $o_t$ collect these rays, observation identities,
uncertainty, and visibility.
The per-frame condition is
$c_t=(o_t,\boldsymbol{\beta},\{P_v^{\mathrm{fix}}\}_v,
P_t^{\mathrm{ego}})$,
where $P_v^{\mathrm{fix}}$ and $P_t^{\mathrm{ego}}$ map world to camera.
Invalid observations are masked, and
$c=(c_1,\ldots,c_T)$ remains fixed during sampling.

\textbf{Learning the motion prior.}
We train a diffusion transformer\cite{tevet2023human}
on AMASS\cite{Mahmood_2019_ICCV}, projecting the same landmarks and
joints under varied cameras, occlusions, noise, and missing observations.
At diffusion step $n$, the model predicts clean motion
$\mathbf{x}_0$ from its noisy counterpart:
{\small
\begin{equation}
\begin{aligned}
\mathbf{x}_n
&= \sqrt{\bar\alpha_n}\mathbf{x}_0
 + \sqrt{1-\bar\alpha_n}\boldsymbol\epsilon,\\
\widehat{\mathbf{x}}_0^{(n)}
&= f_\theta(\mathbf{x}_n,n,c),\\
L_{\mathrm{diff}}
&= \mathbb{E}_{\mathbf{x}_0,n,\boldsymbol\epsilon}
\left[
\frac{\sum_t a_t
\|\widehat{\mathbf{x}}_{0,t}^{(n)}-\mathbf{x}_{0,t}\|_2^2}
{D\sum_t a_t}
\right].
\end{aligned}
\label{eq:human_diffusion}
\end{equation}}
Here $\boldsymbol\epsilon\sim\mathcal{N}(\mathbf{0},\mathbf{I})$,
$\bar\alpha_n$ is the cumulative signal-retention
factor\cite{ho2020denoising}, and $a_t$ masks invalid frames.

\textbf{Multi-view reprojection guidance.}
From Gaussian noise, we alternate denoising, reprojection refinement,
and deterministic DDIM updates.
Let $\mathbf{X}_{tm}(\mathbf{x})$ denote world-space
landmark or hand-joint positions decoded by SMPL-X
from the denormalized rotations and the fitted root pose
and shape above.
We define the reprojection loss as
{\small
\begin{equation}
\begin{aligned}
\mathbf{r}_{tvm}(\mathbf{x})
&= \pi_{tv}\!\left(\mathbf{X}_{tm}(\mathbf{x})\right)
 - \mathbf{u}_{tvm},\\
L_{\mathrm{rep}}(\mathbf{x})
&= \frac{\sum_{t,v,m}w_{tvm}\sum_{d=1}^{2}
 \rho_\delta\!\left(r_{tvm,d}(\mathbf{x})\right)}
 {2\sum_{t,v,m}w_{tvm}}.
\end{aligned}
\label{eq:human_reprojection}
\end{equation}}
Here $\pi_{tv}$ is the calibrated projection,
$\rho_\delta$ is the Smooth-$L_1$ penalty, and $w_{tvm}$
weights reliable, positive-depth observations in undistorted pixels.
Guidance is skipped when $\sum_{t,v,m}w_{tvm}=0$.

Inspired by loss-guided diffusion\cite{song2023lossguided},
we initialize
$\mathbf{y}^{(0)}=\operatorname{sg}(\widehat{\mathbf{x}}_0^{(n)})$,
where $\operatorname{sg}$ stops gradients through the denoiser.
At each guided step $n$, we apply $L$ refinement updates:
{\small
\begin{equation}
\begin{aligned}
\mathbf{g}^{(\ell)}
&= \left.\nabla_{\mathbf{y}}L_{\mathrm{rep}}(\mathbf{y})
 \right|_{\mathbf{y}=\mathbf{y}^{(\ell)}},\\
\mathbf{y}^{(\ell+1)}
&= \Pi_{B_n}\!\left[
 \mathbf{y}^{(\ell)}
 - \eta_n A_\ell(\mathbf{g}^{(0:\ell)})
 \right],\\
\widetilde{\mathbf{x}}_0^{(n)}
&= \mathbf{y}^{(L)}.
\end{aligned}
\label{eq:human_clean_refinement}
\end{equation}}
Here $A_\ell$ is the Adam direction\cite{kingma2015adam},
with moments reset at each guided step, $\eta_n$ is the
step size, and $\Pi_{B_n}$ bounds refinement to a neighborhood
of $\mathbf{y}^{(0)}$.
Gradients pass through SMPL-X and projection to update
only body and finger rotations; cameras, root pose,
and shape remain fixed.

The refined prediction replaces the denoiser output in
the deterministic DDIM update\cite{song2020denoising},
with the noise estimate recomputed accordingly.
Unguided steps use the original prediction.
Guidance uses only late, low-noise steps.

\subsection{Multi-View Object Reconstruction and Tracking}
\label{sec:object_method}

\begin{figure}[tp]
  \centering
  \includegraphics[width=0.9\linewidth]{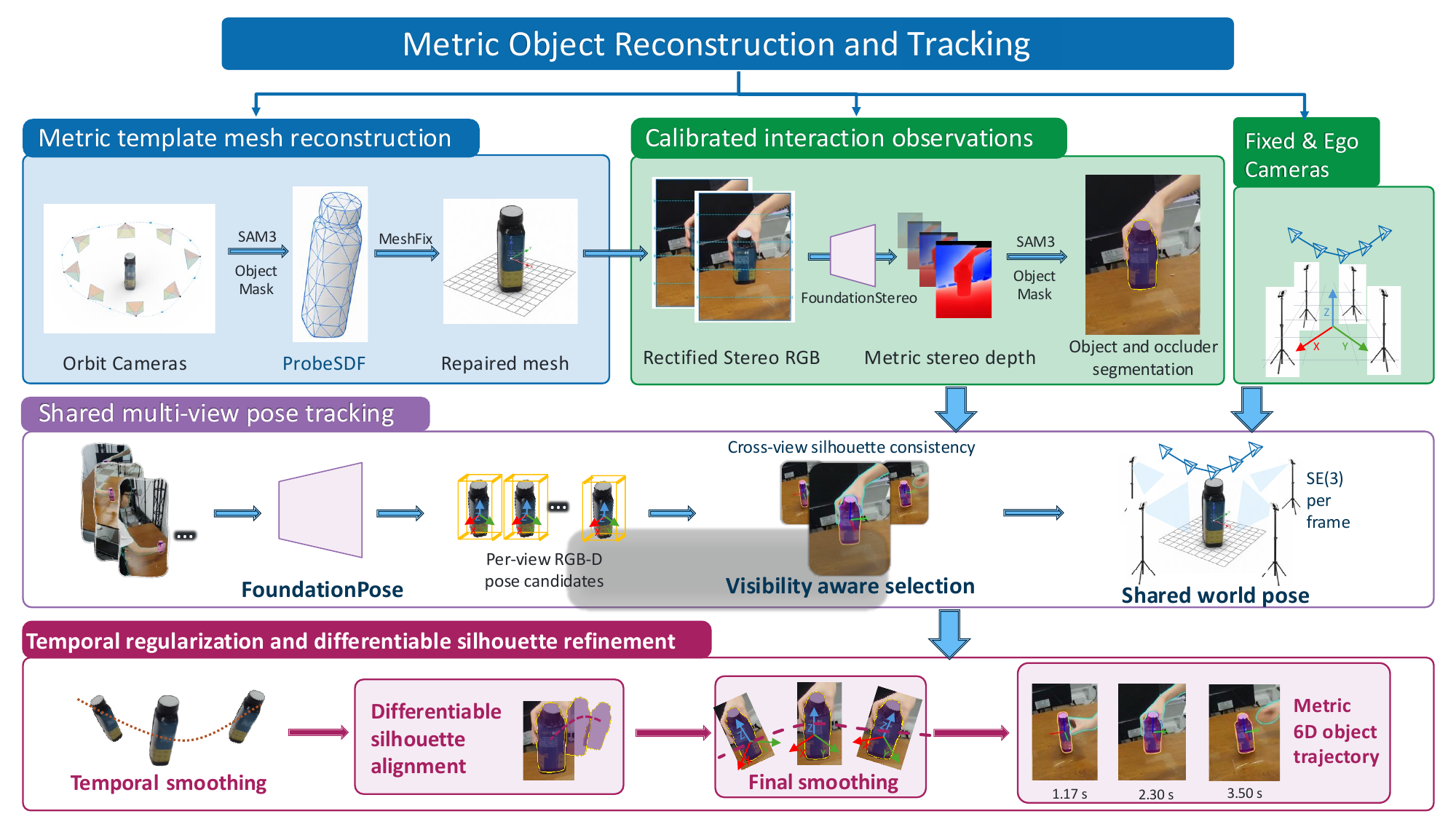}
  \vspace{-10pt}
  \caption{Object reconstruction and tracking. We reconstruct an object mesh, track one object pose using multiple camera views, refine the pose by matching rendered and observed masks, and smooth the resulting trajectory.}
  \label{fig:object_method}
  \vspace{-10pt}
\end{figure}

A video recorded while moving the camera around each object provides images for mesh reconstruction (Fig.~\ref{fig:object_method}). SLAM provides camera poses, and calibrated stereo with depth measurements set distances in meters. ProbeSDF~\cite{Toussaint_2025_CVPR} reconstructs the geometry and appearance of the object from these poses and masked images. The same mesh and its coordinate system are reused to track the object across camera views and recordings.

\textbf{Shared-pose tracking.} FoundationPose~\cite{Wen_2024_CVPR} tracks the object in each camera view using the mesh, RGB, metric depth, intrinsics, and SAM3~\cite{carion2026sam3segmentconcepts} masks. Tracking starts from a frame with a clearly visible object and sufficient valid depth, then proceeds forward and backward. Views with sufficient object visibility and no image-boundary truncation provide pose candidates. When multiple views qualify, mask-based position updates precede per-view tracking. Calibrated camera poses convert all candidates to world coordinates. Each candidate is evaluated by rendering the mesh across views and comparing its masks with the observed masks. The best candidate becomes the shared pose, unless retaining the current source view gives a similar score. All trackers start the next frame from this shared pose. Pose initialization is repeated only when too few reliable observations remain for tracking.

\textbf{Occlusion-aware silhouette refinement.} After temporal smoothing, bounded position and orientation adjustments $\mathbf q$ are optimized at selected timestamps and interpolated for the remaining frames. For frame $t$ and view $v$, shrinking the object mask and removing occluded pixels gives $C_{tv}$. Expanding the object mask gives $P_{tv}$, allowing for uncertain boundaries. The rendered object mask $\widehat M_{tv}(\mathbf q)$ is compared with these regions:
\begin{equation}
\begin{aligned}
L(\mathbf q) = \sum_{t,v}\bigl[
&\lambda_c\ell_{\mathrm{cov}}(\widehat M_{tv}(\mathbf q),C_{tv})\\
+{}&\lambda_s\ell_{\mathrm{spill}}(\widehat M_{tv}(\mathbf q),P_{tv})
\bigr]+R(\mathbf q).
\end{aligned}
\label{eq:object_silhouette}
\end{equation}
The first term penalizes the fraction of pixels in $C_{tv}$ left uncovered by the rendered mesh. The second penalizes rendered pixels outside $P_{tv}$, with larger penalties farther from this region. Pixels near occluders and image borders are excluded. The weights $\lambda_c$ and $\lambda_s$ balance the two terms. The regularization term $R(\mathbf q)$ keeps adjustments small and limits their variation between neighboring selected timestamps. Fixed-camera and valid ego-view observations refine the same object pose; the mesh and camera poses remain unchanged.

\textbf{Temporal stabilization.} Before silhouette refinement, quadratic curves fitted over short time windows smooth object-center positions and local rotation changes. A second pass with a shorter window reduces remaining jitter after refinement. Each continuous tracking segment is processed separately. Both passes use earlier and later frames, so the method runs offline.
\subsection{Cross-Embodiment Retargeting}
\label{sec:retargeting}
\begin{figure}[t]
  \centering
  \includegraphics[width=0.9\linewidth]{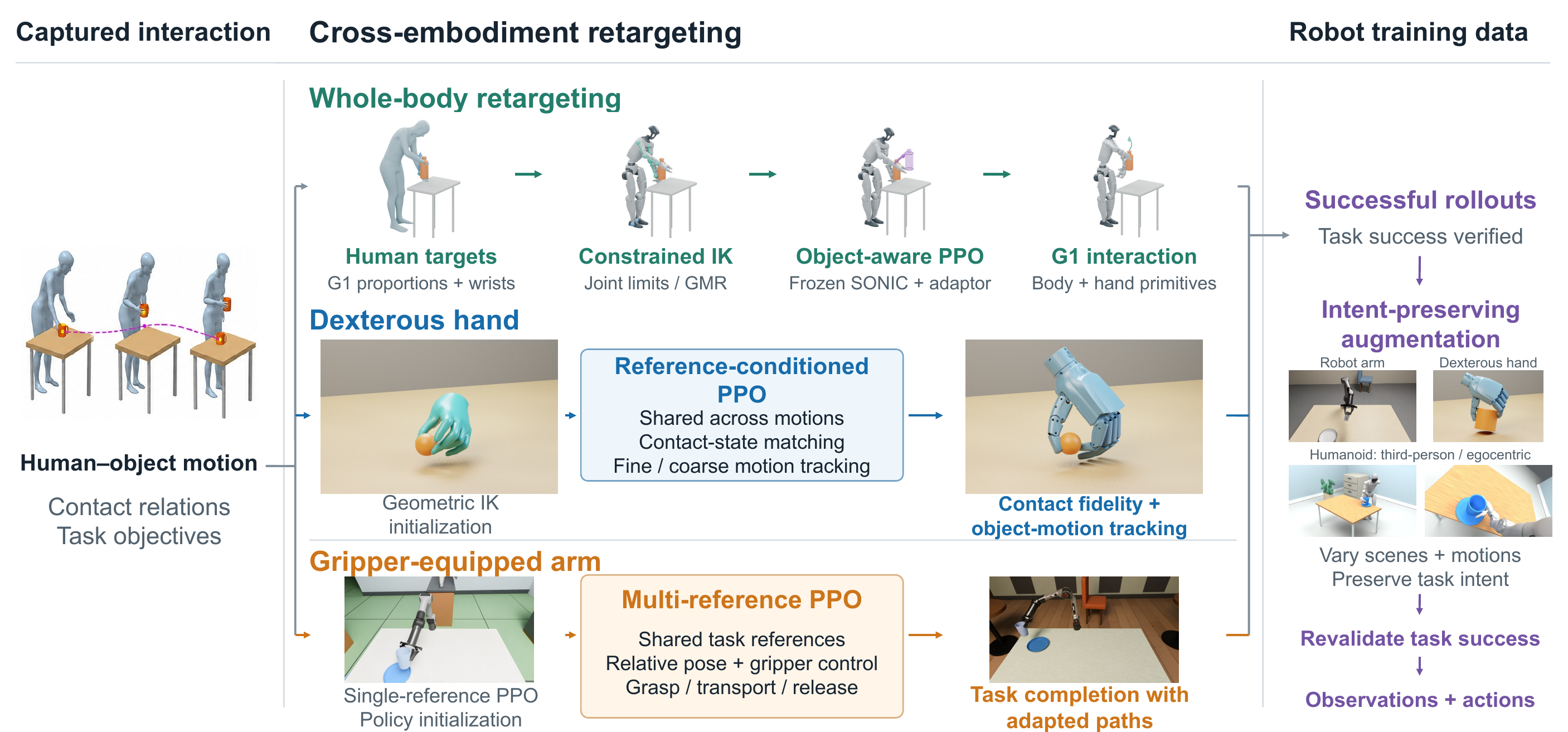}
  \vspace{-10pt}
  \caption{Cross-embodiment retargeting and intent-preserving
  augmentation. Geometric references guide physical policies across embodiments.
  \ifljtOnlyDocument\else
  Humanoids track whole-body motion and object interaction;
  \fi
  dexterous hands preserve contact and object motion; gripper-equipped arms realize the task with
  adaptable paths. Successful rollouts support augmentation of positions
  and paths, with grasp relations preserved and task success physically verified.}
  \label{fig:robot_data}
  \vspace{-15pt}
\end{figure}

% Shared retargeting text; the LJT-only extract omits the whole-body paragraph.

\textbf{Intent-based retargeting.}
We transfer interaction intent across embodiments by preserving contact
relations and task outcomes (Fig.~\ref{fig:robot_data}). Geometric
references guide PPO\cite{schulman2017proximal} to realize the interaction
under each robot's kinematic and physical constraints.
\ifljtOnlyDocument\else
Humanoids coordinate whole-body motion with object
interaction;
\fi
dexterous hands emphasize contact and object-motion fidelity, while
gripper-equipped arms preserve task completion with adaptable paths.

\ifljtOnlyDocument\else
\textbf{Whole-body retargeting.}
We convert reconstructed motion into a kinematic humanoid reference
using the GRAIL workflow\cite{xie2026grailgeneratinghumanoidlocomanipulation}.
Body and wrist targets are derived from robot-proportioned SMPL-X
motion after checking hand--object alignment in the shared metric
frame. GMR\cite{araujo2025retargetingmattersgeneralmotion} matches
these targets through differential IK with joint and velocity limits,
while retaining the object trajectory as a reference. An object-aware PPO adaptor adds
latent residuals before quantization in a frozen SONIC
controller\cite{luo2025sonic} and commands binary open/close pickup
primitives. Joint-position targets drive the robot, and the object moves
through simulated contact dynamics. Each rollout records states, actions, next states, and reference
motion, distinguishing the intended interaction from its physical
execution. The humanoid robot configuration is given in
Sec.~\ref{sec:g1_experiment}.
\fi

\textbf{Dexterous hand.}
Starting from geometric inverse kinematics with palm alignment and
Interaction Mesh\cite{ho2010spatial}, we learn a reference-conditioned PPO
policy shared across reference motions. The objective couples
object-motion tracking with agreement between simulated fingertip contact
states and valid reference contacts. Contact supervision thus constrains
how the robot interacts with the object, complementing geometric motion
alignment. Fine and coarse kernels on hand and object tracking encourage
precision near the reference while retaining guidance under larger
deviations.

\textbf{Gripper-equipped arm.}
Geometric planning with cuRobo\cite{sundaralingam2023curobo} provides
feasible motion references for each task. A shared PPO policy learns
across these references, guided by object motion and the task objective
while adapting execution paths to the arm's kinematics. We further vary
object layouts and motion paths, retaining physically
validated variants that preserve the task intent.

\subsection{Dataset Generation}
\label{sec:dataset}

\textbf{Episodes and annotations.} Each episode links reconstructed human--object motion to a retargeted robot rollout on a common timeline. Robot trajectories, gripper states, object poses, and task descriptions accompany the observations, with RGB-D, segmentation, validity masks, and calibration where available. Metric meshes and world-frame trajectories connect reconstruction to simulation; reference motion remains distinct from physical execution. \par 
\iffalse
\input{sections/ljt_geometric_augmentation}
\fi
\par
\textbf{Appearance-guided rendering augmentation.} A vision--language model generates text-and-image-conditioned appearance references to guide material, texture, and lighting variations in Blender, which replays trajectories to render synchronized multi-view images, depth, and segmentation.
\par
\textbf{HOI corpus.} With this system we have recorded 98.25\,h of human--object interaction across everyday manipulation and loco-manipulation behaviors in both laboratory and ordinary indoor environments. A session requires only placing the tripod-mounted stereo cameras and putting on the head-mounted camera; calibration runs automatically from the recordings themselves and uses no calibration object, so no studio infrastructure or manual measurement step is involved.

\section{Experiments}
\label{sec:experiments}

We organize the experiments around three questions.
(Q1) Is the multi-view HOI reconstruction metrically accurate without markers or
calibration targets?
(Secs.~\ref{sec:calibration_experiment}--\ref{sec:human_experiment}).
(Q2) Can the reconstructed HOIs be effectively transferred across diverse robot embodiments?
(Secs.~\ref{sec:g1_experiment} and~\ref{sec:ljt_hand_exp}).
(Q3) Do MiroHOI-generated demonstrations improve downstream real-world robot policy learning?
(Sec.~\ref{sec:ljt_arm_exp}).
% \subsection{Experiment Overview}
% % \label{sec:setup}
% % \textbf{Scope.}
% The evaluation covers capture calibration, human and object reconstruction,
% retargeting to dexterous hands and gripper-equipped arms
% whole-body tracking. Component experiments assess individual stages,
% whereas robot execution evaluates the complete data workflow under a
% specified retargeter and controller.

% \textbf{Capture setup.}
% {\color{yuyangnote}Self-collected sequences use the capture configuration and
% shared video timeline described in Secs.~\ref{sec:capture}
% and~\ref{sec:temporal_sync}.}
% Per-view metric depth is estimated with
% FoundationStereo\cite{Wen_2025_CVPR}, and an optional head-mounted
% egocentric camera is registered to the same world frame. Unless stated
% otherwise, every stage of a given experiment consumes the same calibration,
% timeline, and reconstructed assets.
% \draftnote{Insert camera placement and working volume, native recording frame rate,
% egocentric device and its usage rate, and the scene and lighting conditions
% used for recording.}

% \textbf{Embodiments.}
% Downstream evaluation covers a G1 humanoid for whole-body
% loco-manipulation, a dexterous hand, and a robot arm.
% \draftnote{Confirm robot models, hand and arm versions, simulator and
% controller versions, control rate, and whether each evaluation runs in
% simulation, on hardware, or both.}

% \textbf{Model implementation details.}
% \draftnote{Details of the model training and inference.}

% YYY: measured acoustic synchronization performance.
\begingroup
\subsection{Targetless Calibration}
\label{sec:calibration_experiment}
The evaluation uses 18 sequences captured by four fixed stereo cameras with known intrinsics and calibrated left-to-right camera poses. All methods receive the same images from four synchronized timestamps, including the ego view. Shared masks exclude matches on people and manipulated objects; the input images remain unchanged. Comparisons include COLMAP~\cite{Schonberger_2016_CVPR} and a variant that replaces RoMa matches with MASt3R~\cite{Leroy_2024_ECCV} matches in our pipeline. Our method combines all four timestamps to solve for one pose per fixed camera, using stereo depth to obtain distances in meters.

AprilTag~\cite{Olson_2011} provides reference camera poses. One camera defines the coordinate origin, leaving three cameras per sequence and 54 poses for evaluation. Rotation error $e_R$ and camera-center distance $e_C$ are summarized by taking the median over valid reference frames for each camera--sequence pair, then across pairs. No alignment or scale is fitted to the references. Tag information is used only for evaluation, although the boards remain visible.

\textbf{Ablation.} Refining camera poses and 3D points using both stereo images reduces position error from 10.42 to 7.65\,cm, but increases rotation error from 0.84 to 0.95$^\circ$ (Table~\ref{tab:stereo_rig_calibration}). Dividing right-image errors by four gives 0.87$^\circ$ and 7.72\,cm. The main method weights both images equally, without tuning against AprilTag results. Three sequences reach the computation limit before convergence and remain included.

\textbf{Comparison.} COLMAP returns 11 of 54 camera poses, with median errors of 2.70$^\circ$ and 14.30\,cm on those poses. Replacing RoMa with MASt3R matches in our pipeline gives 1.06$^\circ$ and 8.10\,cm across all 54 poses, compared with 0.95$^\circ$ and 7.65\,cm using RoMa (Table~\ref{tab:sfm_calibration_comparison}). RoMa gives lower errors under the same solver settings. Nine MASt3R-variant sequences reach the computation limit before convergence, compared with three using RoMa. COLMAP errors cover only its returned poses and cannot be directly compared with these full-dataset values.
\begin{table}[t]
\centering
\caption{Camera calibration ablation and comparison on 18 recordings.
}
\vspace{-10pt}
\label{tab:stereo_rig_calibration}
\label{tab:sfm_calibration_comparison}
\footnotesize
\setlength{\tabcolsep}{3pt}
\resizebox{0.7\linewidth}{!}{
\begin{tabular}{lrrc}
\toprule
Method & $e_R$ ($^\circ$) & $e_C$ (cm) & Available Poses \\
\midrule
\multicolumn{4}{l}{\textit{Ablation}} \\
VGGT + scale
    & 1.81 & 14.68 & 54/54 \\
Epipolar + scale
    & \textbf{0.84} & 10.42 & 54/54 \\
Stereo refinement (ours)
    & 0.95 & \textbf{7.65} & 54/54 \\
Reduced right-view weight
    & 0.87 & 7.72 & 54/54 \\
\midrule
\multicolumn{4}{l}{\textit{Comparison: 18 scenes}} \\
COLMAP~\cite{Schonberger_2016_CVPR}
    & 2.70 & 14.30 & 11/54 \\
MASt3R~\cite{Leroy_2024_ECCV}
    & 1.06 & 8.10 & 54/54 \\
Ours
    & \textbf{0.95} & \textbf{7.65} & 54/54 \\
\bottomrule
\end{tabular}}
\vspace{-15pt}
\end{table}

\subsection{Object Tracking}
\label{sec:object_experiment}
\textbf{Protocol.} The evaluation compares 17 recordings with MoCap, using body markers to align timestamps and coordinate systems. For each 1\,s interval, the tracked object poses at its endpoints determine the object's motion. This motion transforms the starting MoCap marker center, and the resulting position is compared with the measured endpoint. Rotation changes are compared separately. All configurations use the same 11,684 valid intervals, without fitting or rescaling tracked trajectories to MoCap. Errors are averaged within each recording, then equally across recordings.

All configurations use the same RGB images, depth, masks, camera poses, and ProbeSDF~\cite{Toussaint_2025_CVPR} meshes. Starting from multi-view FoundationPose (Multi-view FP), successive stages add mask-based position updates, smoothing, silhouette refinement to match masks across views, and final smoothing (Full); see Sec.~\ref{sec:object_method}. For temporal evaluation, a common point is placed at the MoCap marker center in the same starting frame. Each configuration's tracked poses determine this point's trajectory. Consecutive 30\,Hz samples provide velocities and accelerations. Reported metrics include RMS linear and angular acceleration ($a$, $\alpha$) and velocity errors against MoCap ($e_v$, $e_\omega$). Evaluation adds no smoothing or filling of missing frames.

\textbf{Results.} Full reduces position error from 28.53 to 23.88\,mm and rotation error from 21.24 to 19.98$^\circ$ relative to Multi-view FP, corresponding to reductions of 16.3\% and 5.9\% (Table~\ref{tab:object_tracking}). The + Smoothing configuration gives the lowest motion errors, at 23.53\,mm and 19.44$^\circ$. Among tracking configurations, Full has slightly higher motion errors but the lowest accelerations and velocity errors against MoCap. Smoothing provides most of the improvement, while Full improves smoothness and velocity agreement with MoCap.
\begin{table}[t]
\centering
\caption{Object motion accuracy and temporal stability.
 MoCap is shown as a reference; among tracking configurations, the lowest and second-lowest values for each metric are bold and underlined, respectively.}
\vspace{-10pt}
\label{tab:object_tracking}
\footnotesize
\setlength{\tabcolsep}{2pt}
\resizebox{0.7\linewidth}{!}{
\begin{tabular}{@{}lrrrrrr@{}}
\toprule
& \multicolumn{2}{c}{Motion error}
& \multicolumn{4}{c}{Temporal metrics} \\
\cmidrule(lr){2-3}\cmidrule(l){4-7}
Configuration & Position & Rotation & $a$ & $\alpha$ & $e_v$ & $e_\omega$ \\
& (mm) & ($^\circ$) & (m/s$^2$) & ($^\circ$/s$^2$) & (m/s) & ($^\circ$/s) \\
\midrule
MoCap & -- & -- & 1.25 & 960.0 & -- & -- \\
\midrule
Multi-view FP & 28.53 & 21.24 & 23.23 & 9566.0 & 0.479 & 215.35 \\
+ Mask update & 27.67 & 21.03 & 24.19 & 9882.0 & 0.494 & 215.60 \\
+ Smoothing
& \textbf{23.53} & \textbf{19.44}
& \underline{2.99} & \underline{1620.6}
& 0.118 & \underline{77.06} \\
+ Silhouette
& 23.98 & 20.02
& 3.01 & 1626.6 & \underline{0.117} & 77.15 \\
Full
& \underline{23.88} & \underline{19.98}
& \textbf{1.81} & \textbf{942.1}
& \textbf{0.104} & \textbf{71.25} \\
\bottomrule
\end{tabular}}
 \vspace{-5pt}
\end{table}
\subsection{Human Motion Reconstruction}
\label{sec:human_experiment}

\textbf{Protocol.}
We compare MiroHOI, MAMMA~\cite{cuevas2026mamma}, SAM3DBody~\cite{yang2026sam3dbody}, and GVHMR~\cite{shen2024gvhmr}
on 49 RICH~\cite{Huang_2022_CVPR} sequences (24,862 frames).
MAMMA and MiroHOI use four calibrated views and ground-truth person
boxes; GVHMR and SAM3DBody are monocular.
We evaluate 22 body joints and vertices on the common SMPL\cite{loper2015smpl}
mesh.

\textbf{Metrics.}
MPJPE and PVE use pelvis alignment; PA-MPJPE uses per-frame
Procrustes alignment.
RTE is aligned root-trajectory error normalized by ground-truth path
length. Jitter measures joint jerk; foot sliding (FS) measures
foot-vertex displacement during ground-truth contact.

\textbf{Results.}
MiroHOI achieves the lowest MPJPE, PVE, RTE, Jitter, and FS
(Table~\ref{tab:rich_reconstruction}), covering pelvis-aligned pose,
root trajectory, and temporal quality. Relative to MAMMA, Jitter
and FS decrease by 80\% and 50\% (72\% and 1.5\% relative to GVHMR).
MAMMA retains a slight advantage in PA-MPJPE (22.48 vs.\ 22.67\,mm),
which removes per-frame similarity transforms.
Sec.~\ref{sec:g1_experiment} evaluates these motions through physical
tracking with a shared robot pipeline.

\begin{table}[t]
    \centering
    \caption{Body reconstruction on RICH. Pose errors and FS: mm;
    RTE: \%. Jitter uses the evaluator's scaling.
    $\downarrow$: lower is better. Best/second-best results are
    bold/underlined.}
    \vspace{-4pt}
    \label{tab:rich_reconstruction}
    \small
    \renewcommand{\arraystretch}{1.15}
    \setlength{\tabcolsep}{4pt}
    \resizebox{0.88\linewidth}{!}{
    \begin{tabular*}{\columnwidth}{@{\extracolsep{\fill}}lrrrrrr@{}}
        \toprule
        Method & PA-MPJPE$\downarrow$ & MPJPE$\downarrow$ & PVE$\downarrow$
        & RTE$\downarrow$ & Jitter$\downarrow$ & FS$\downarrow$\\
        \midrule
        MAMMA~\cite{cuevas2026mamma}
        & \textbf{22.48} & \underline{42.89} & \underline{55.28}
        & \underline{0.33} & 17.25 & 5.33\\
        SAM3DBody~\cite{yang2026sam3dbody}
        & 38.63 & 83.41 & 102.79 & 1.80 & 27.80 & 25.08\\
        GVHMR~\cite{shen2024gvhmr}
        & 36.04 & 61.18 & 75.50 & 2.41 & \underline{12.49} & \underline{2.73}\\
        MiroHOI (ours)
        & \underline{22.67} & \textbf{39.70} & \textbf{49.97}
        & \textbf{0.32} & \textbf{3.45} & \textbf{2.69}\\
        \bottomrule
    \end{tabular*}}
    \vspace{4pt}
\end{table}

% \begin{figure}[!htbp]
%   \centering
%   \includegraphics[width=\linewidth]{human_reconstruction_results.png}
%   \caption{RICH evaluation schematic. Local pose accuracy, global motion,
%   and temporal stability are evaluated on common frames with shared joint
%   and alignment conventions. Input views differ across methods.}
%   \label{fig:human_reconstruction_results}
% \end{figure}
% }

\subsection{Humanoid Interaction Tracking}
\label{sec:g1_experiment}

\textbf{Protocol.}
We evaluate Unitree G1 (29 body and seven actuated joints per hand) on ten matched interactions per source: MoCap, MAMMA\cite{cuevas2026mamma},
and MiroHOI. MoCap is the reference upper bound.
Both visual methods share recordings, calibration, and object trajectories, isolating human reconstruction. All sources use
identical morphology adaptation, GMR retargeting, and GRAIL tracking
(Sec.~\ref{sec:retargeting}), with fixed assets and physical settings, initialization, and training. Each source--interaction pair uses 48 full-reference rollouts from three evaluation seeds (16 replicas each).

\textbf{Metrics.}
Following InterMimic~\cite{xu2025intermimic}, we report full-reference tracking
success rate (SR), executed-duration progress, body MPJPE, and object-point error $E_O$ over 480 rollouts per source.
Preprocessing failures score zero SR/progress.
Termination thresholds are 0.25\,m root-height deviation,
1.0\,rad root-orientation deviation, 0.5\,m object-point error,
or required contact loss beyond $0.33$\,s.
MPJPE and $E_O$ use
fixed joint/surface-point sets against each retargeted reference
in world coordinates (cm), averaged over executed steps and then
equally across nonempty rollouts.

\textbf{Results.}
MoCap, the reference upper bound, stays ahead on all four metrics
(Table~\ref{tab:g1_tracking}).
Compared with MAMMA, MiroHOI increases SR from 64.94\% to 76.72\%
and progress from 72.21\% to 87.69\%, while reducing MPJPE
from 20.86 to 11.31\,cm and $E_O$ from 11.70 to 6.42\,cm.
Figure~\ref{fig:g1_rollout} shows an example rollout.

\begin{table}[t]
  \centering
  \caption{Humanoid tracking on ten matched interactions per source.
  MoCap is a reference upper bound. 
  The best visual-method results are bold.
  % $\uparrow$/$\downarrow$: higher/lower is better.
  }
  \vspace{-5pt}
  \label{tab:g1_tracking}
  \small
  \setlength{\tabcolsep}{5pt}
  \resizebox{0.65\linewidth}{!}{
  \begin{tabular}{lcccc}
    \toprule
    Source & SR $\uparrow$ & MPJPE $\downarrow$
      & $E_O$ $\downarrow$ & Progress $\uparrow$ \\
    & (\%) & (cm) & (cm) & (\%) \\
    \midrule
    MoCap (reference) & 85.33 & 5.17 & 4.09 & 92.62 \\
    \midrule
    MAMMA\cite{cuevas2026mamma} & 64.94 & 20.86 & 11.70 & 72.21 \\
    MiroHOI (ours) & \textbf{76.72} & \textbf{11.31} & \textbf{6.42} & \textbf{87.69} \\
    \bottomrule
  \end{tabular}}
  \vspace{6pt}
\end{table}

\begin{figure}[t]
  \centering
  \includegraphics[width=\linewidth]{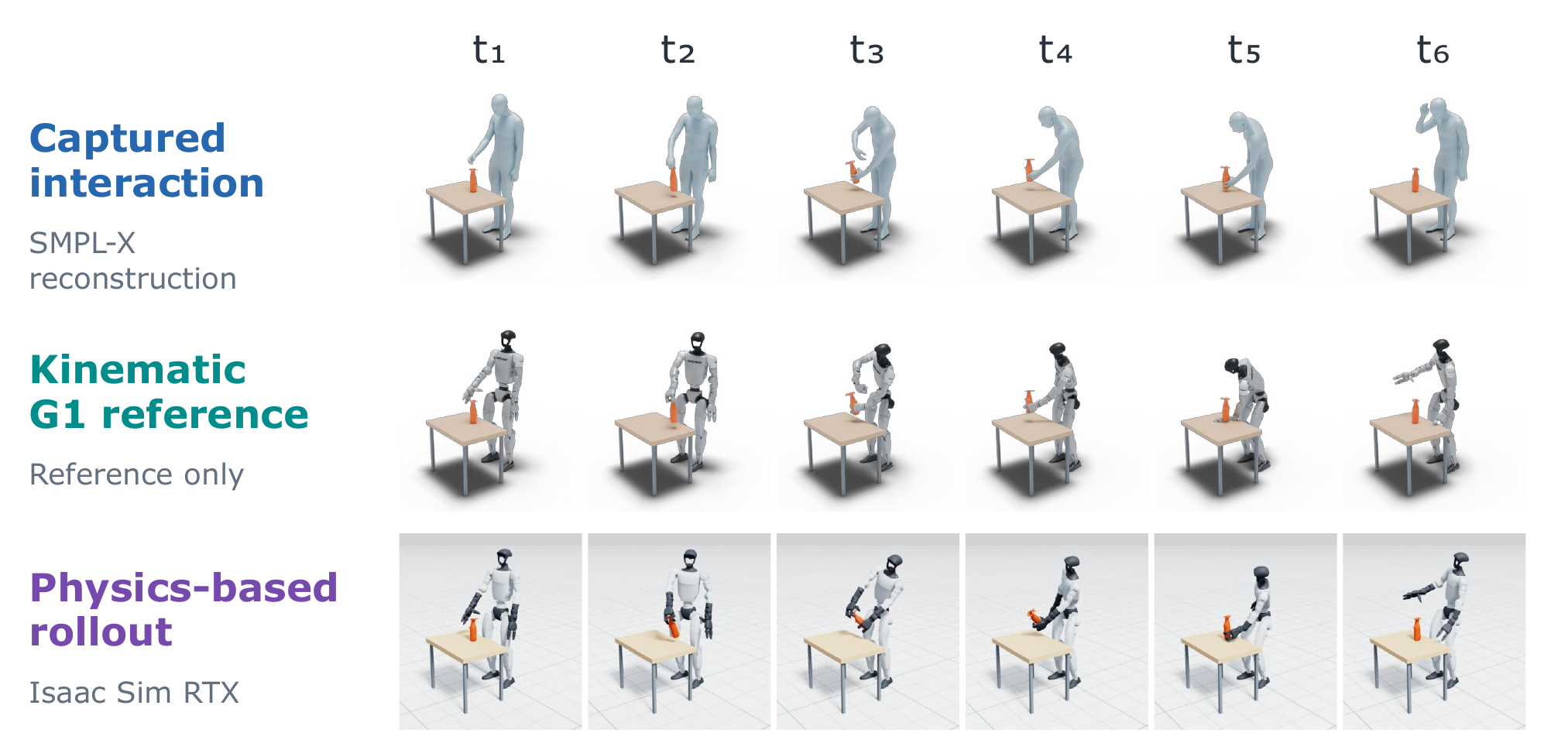}
  \vspace{-18pt}
  \caption{Humanoid interaction example. Reconstructed human motion, the
  retargeted humanoid reference, and the physical rollout are shown at
  corresponding times.}
  \label{fig:g1_rollout}
  \vspace{6pt}
\end{figure}

\subsection{Dexterous-Hand Retargeting}
\label{sec:ljt_hand_exp}

We evaluate Dexplore~\cite{xu2025dexplore}, ManipTrans~\cite{li2025maniptrans},
and Ours on GRAB~\cite{taheri2020grab} and OakInk2~\cite{Zhan_2024}
using complete rollouts (Table~\ref{tab:hand_retargeting_results};
Fig.~\ref{fig:grab_retargeting}).
Object tracking is measured by Acc5, the percentage of frames with
object-point error below 5\,cm, and MedADD, the median trajectory-level
tracking error. Pass requires rollout completion, object-point error
below 10\,cm in at least 80\% of frames, a temporal 95th-percentile error
of at most 20\,cm, and no five consecutive frames above 50\,cm.
These temporal constraints explicitly penalize transient deviations and
sustained tracking failures, providing a demanding assessment of tracking
consistency throughout robot execution. MiroHOI achieves the highest Pass
and Acc5 and the lowest MedADD on both datasets, demonstrating superior
full-rollout tracking accuracy and consistency.

% Detailed metric definitions retained for the evaluation protocol:
% Object-point error (ADD) is the mean distance between corresponding
% object-surface points in the robot rollout and reference.
% MedADD is the median across motions of ADD averaged over time and repeats.
% Pass requires completion, at least 80% of frames below 10 cm ADD,
% temporal 95th-percentile ADD <= 20 cm, and no five consecutive frames
% above 50 cm ADD.

% 导言区需要：\usepackage{multirow}
\begin{table}[t]
\centering
\caption{Full-duration dexterous-hand retargeting over ten evaluation runs.
Entries report left and right hands under our common evaluation protocol.}
\vspace{-5pt}
\label{tab:hand_retargeting_results}
\fontsize{8.5}{10}\selectfont
\setlength{\tabcolsep}{2pt}
\resizebox{0.65\linewidth}{!}{
\begin{tabular}{@{}llccc@{}}
\toprule
Dataset & Method & Pass (\%)$\uparrow$ & Acc5 (\%)$\uparrow$ & MedADD (cm)$\downarrow$ \\
\midrule
\multirow{3}{*}{GRAB}
 & Dexplore       & -- / 89.12 & -- / 60.38 & -- / 4.07 \\
 & ManipTrans     & 3.64 / 3.05 & 52.63 / 42.65 & 20.60 / 18.70 \\
 & Ours & \textbf{92.73 / 91.16} & \textbf{88.19 / 92.55} & \textbf{1.03 / 1.10} \\
\midrule
\multirow{2}{*}{OakInk2}
 & ManipTrans     & 17.41 / 13.78 & 22.72 / 19.80 & 17.71 / 20.75 \\
 & Ours & \textbf{75.40 / 87.90} & \textbf{72.99 / 87.39} & \textbf{1.42 / 0.85} \\
\bottomrule
\end{tabular}}
\vspace{6pt}
\end{table}
\begin{figure}[t]
  \centering
  \includegraphics[width=0.9\linewidth]
  {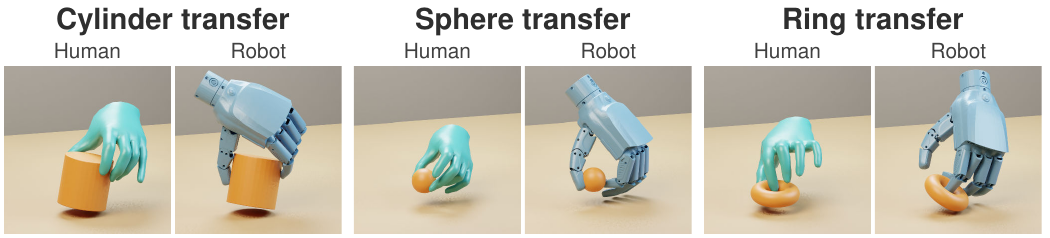}
  \vspace{-4pt}
  \caption{Dexterous-hand retargeting across object geometries.
  Human reference (left) and robot execution (right) within each pair are shown at
  corresponding grasp frames from cylinder, sphere, and ring transfers.
  Close-up renderings show the recorded hand and object configurations.}
  \label{fig:grab_retargeting}
  \vspace{6pt}
\end{figure}

\FloatBarrier

\subsection{VLA Policy Learning}
\label{sec:ljt_arm_exp}
\textbf{Setting.}
For each data condition, we jointly fine-tune one $\pi_{0.5}$~\cite{physicalintelligence2025pi05} policy
across three tasks for an AgileX Piper robot arm, using the same training settings.
Per task, Teleop-only uses 60 real-robot demonstrations, whereas Mixed uses
30 real-robot and 30 simulated trajectories generated from 30 human
demonstrations. Both conditions total 180 trajectories across three tasks,
while Mixed halves real-robot data collection.
Evaluation uses 50 trials per task in matched layouts and 30 in
OOD layouts with unseen backgrounds and object positions.

\textbf{Results.}
Mixed substantially outperforms Teleop-only across all three tasks in
both regimes (Table~\ref{tab:vla_results}). Mean success increases from
36.0\% to 84.0\% in matched layouts and from 24.4\% to 63.3\% in OOD
layouts. These gains demonstrate that our generated data improves both
task execution in familiar scenes and generalization to unseen backgrounds
and object positions while using half as many real-world demonstrations.

\begin{table}[!htbp]
\centering
\caption{Real-world robotic arm VLA task success (\%).}
\vspace{-4pt}
\label{tab:vla_results}
\footnotesize\setlength{\tabcolsep}{3pt}
\resizebox{0.6\linewidth}{!}{\begin{tabular}{lrrrr}
\toprule
Data condition & Box in & Box out & Stack & Mean \\
\midrule
\multicolumn{5}{l}{\textit{Matched layout}} \\
Teleop-only & 36.0\% & 28.0\% & 44.0\% & 36.0\% \\
Mixed & \textbf{76.0\%} & \textbf{92.0\%} & \textbf{84.0\%} & \textbf{84.0\%} \\
\midrule
\multicolumn{5}{l}{\textit{OOD layouts (unseen backgrounds \& object positions)}} \\
Teleop-only & 16.7\% & 33.3\% & 23.3\% & 24.4\% \\
Mixed & \textbf{53.3\%} & \textbf{76.7\%} & \textbf{60.0\%} & \textbf{63.3\%} \\
\bottomrule
\end{tabular}}
\vspace{4pt}
\end{table}

\section{Conclusion and Future Work}
We have presented MiroHOI, a portable, marker-free system that bridges
multi-view human--object interaction and cross-embodiment robot learning,
turning marker-free human recordings into executable trajectories and
training data across embodiments.
Experiments across calibration, human and object reconstruction, and
retargeting to humanoid, dexterous-hand, and robot-arm embodiments
demonstrate the effectiveness of the system.
A natural next step is to use such data to train a foundation model for
whole-body loco-manipulation. Work in this direction is still at an
early stage, and the amount of data it requires is well
beyond what we have collected, which we regard as future work.
We also plan to broaden what the system records. Human behavior is
driven by more than the motion and geometry we currently observe, and
capturing complementary signals such as tactile sensing and gaze would
describe an interaction more completely.

% \subsection{Failure Cases}
% Evaluate failures from insufficient views, poor depth or masks, global
% human-input errors, symmetry, and robot mismatch. Runtime reports must
% specify hardware, resolution, frames, and stages; offline speed is not
% causal real-time performance.

% \section{Conclusion and Future Work}
% \label{sec:conclusion}

% \draftnote{After experiments, summarize verified findings, limitations in
% capture, reconstruction, transfer and execution, and concrete future work;
% do not turn planned experiments into claims.}

\FloatBarrier

\bibliographystyle{IEEEtran}
\bibliography{references}
\end{document}